%% file: main.tex
\documentclass[]{spie}
\usepackage[T1]{fontenc}
\usepackage{mathptmx,courier}
\usepackage{amsmath,graphicx,array,tabularx,booktabs,float}
\usepackage{xurl,etoolbox}
\usepackage[hidelinks]{hyperref}
\hypersetup{pdftitle={Reference key and value guidance for rectified flow image editing with latent look ahead},pdfauthor={Lei Yurun; Deli Chen; Zhen Tong; Xiyu Wan; Xu Liu},pdfsubject={Reference key and value guidance with latent look ahead for rectified flow image editing}}
\title{Reference key and value guidance for rectified flow image editing with latent look ahead}
\author{Lei Yurun\supit{a}, Deli Chen\supit{b}, Zhen Tong\supit{c}, Xiyu Wan\supit{d}, Xu Liu\supit{e,*}
\skiplinehalf
\supit{a}Beijing University of Technology\\
\supit{b}University of California, San Diego\\
\supit{c}Nanjing University of Posts and Telecommunications; \supit{d}Northeastern University\\
\supit{e}University of Washington}
\authorinfo{Author emails: Lei Yurun, \nolinkurl{leiyurun@emails.bjut.edu.cn}; Deli Chen, \nolinkurl{dec022@ucsd.edu}; Zhen Tong, \nolinkurl{P25000705@njupt.edu.cn}; Xiyu Wan, \nolinkurl{wan.xiy@northeastern.edu}. \supit{*}Corresponding author: Xu Liu, \nolinkurl{xliu28@uw.edu}.}
\renewcommand{\subsectfont}{\raggedright\normalsize\bfseries}
\patchcmd{\thebibliography}{\arabic{enumi}.}{[\arabic{enumi}]}{}{}
\makeatletter
\long\def\@makecaption#1#2{\vskip\abovecaptionskip
  {\small\setlength{\parindent}{1.5em}\indent #1. #2\par}
  \vskip\belowcaptionskip}
\makeatother
\usepackage{xcolor}
\begin{document}
\maketitle
\begin{abstract}

\input{abstract.tex}

\end{abstract}
\input{body.tex}

\input{references.tex}
\end{document}

%% file: abstract.tex
Text-guided image editing aims to apply prompt-specified changes while keeping unedited regions intact. In this paper, we present a training-free editing method for rectified flow transformers that combines budget-preserving reference key/value (K/V) guidance with latent look-ahead correction. At the attention level, our method retrieves source image tokens while keeping the native text-attention weight constant at each modified layer, which preserves prompt alignment. At the trajectory level, latent look-ahead estimates future state drift by running a short virtual rollout and comparing its endpoint against the inverted reference state at the same timestep. Using a local identity-transport approximation and root-mean-square (RMS) update clipping, this future residual corrects the current latent state before the virtual rollout is discarded. Experiments on PIE-Bench with FLUX.1-dev show that combining attention feature reuse with look-ahead correction improves background preservation while maintaining competitive text alignment compared to recent flow-based editing baselines.

%% file: body.tex
\section{Introduction}\label{introduction}
Text-guided image editing requires a model to modify target attributes according to a text prompt while preserving background details and subject identity~\cite{ref1,ref10}. Diffusion models and deterministic inversion methods established the early foundation for this task~\cite{ref2,ref10,ref11,ref39}. More recently, rectified flow and flow matching models paired with transformer architectures have become standard backbones for image generation and editing~\cite{ref3,ref4,ref5,ref6,ref7,ref29}. In these models, deterministic inversion maps a source image to a latent noise trajectory, providing a structured starting point for editing~\cite{ref8,ref9}.

Despite this progress, inversion-based editing faces a clear trade-off. Strong constraints from the source image can block the requested edit—preserving original colors, poses, or object shapes—whereas weak constraints allow the generation trajectory to drift, altering background regions and object identity (see Fig.~\ref{fig:mug-comparison}). Previous methods often address this issue through external edit masks, per-image fine-tuning, or direct attention swapping~\cite{ref10,ref11,ref38}.

\begin{figure}[h]
\input{figure_mug.tex}
\end{figure}

In this work, we separate attention-level feature retention from trajectory-level latent correction in a frozen rectified flow model. First, at the attention level, we use a budget-preserving reference K/V retrieval mechanism that injects source image context while keeping the native text-attention weight unchanged~\cite{ref20}. This prevents source features from weakening the text prompt. Second, at the trajectory level, we introduce a latent look-ahead step that runs a short virtual rollout to measure future drift from the inverted reference path. To prevent large updates from erasing the intended edit, we bound the correction using root-mean-square (RMS) clipping relative to the current latent state. Our experiments on PIE-Bench show that moderate reference K/V reuse stabilizes image structure, allowing a gentle look-ahead correction to preserve non-target content without suppressing the requested edit.

\section{Related Work}\label{related-work-and-study-positioning}

\subsection{Inversion and Prompt-Conditioned Editing}\label{inversion-and-prompt-conditioned-editing}
Deterministic inversion in diffusion models was introduced with DDIM~\cite{ref2}, followed by cross-attention control in Prompt-to-Prompt~\cite{ref10} and unconditional embedding optimization in Null-Text Inversion~\cite{ref11}. For rectified flows, RF-Inversion formulates a controlled ODE for inversion~\cite{ref8}, RF-Solver reduces integration error with higher-order solvers~\cite{ref9}, and FireFlow reuses intermediate velocities for faster inversion~\cite{ref17}. PDLS separates structural and semantic guidance for corrupted-image inversion~\cite{ref38}. Rather than modifying the inversion solver, our method focuses on reverse-time trajectory correction using time-matched virtual rollouts.

Other editing approaches avoid standard inversion or rely on spatial masks. EDICT uses coupled transformations for exact inversion~\cite{ref23}, SDEdit adds intermediate noise before denoising~\cite{ref24}, and FlowEdit builds direct transport between source and target velocities without inversion~\cite{ref21}. DiffEdit estimates edit masks from conditional predictions~\cite{ref25}, while InstructPix2Pix trains a conditional editor on synthetic pairs~\cite{ref26}. Blended Diffusion~\cite{ref30} and Blended Latent Diffusion~\cite{ref31} composite source latents outside a user mask, while Imagic~\cite{ref32} and DiffusionCLIP~\cite{ref33} fine-tune model weights or embeddings. In contrast, our method is both training-free and mask-free.

\subsection{Attention Feature Reuse}\label{attention-reuse-is-established-prior-work}
Reusing cached source features during sampling is a common strategy for structure preservation. MasaCtrl replaces target keys and values with source features in self-attention layers~\cite{ref12}, and RF-Edit shares source values along the rectified-flow trajectory~\cite{ref9}. Plug-and-Play Diffusion Features~\cite{ref22}, Stable Flow~\cite{ref27}, and ReFlex~\cite{ref28} inject spatial features or adapt attention across selected transformer blocks. However, directly interpolating source and target keys or values inside joint attention changes the softmax denominator, which alters the attention weight assigned to text tokens.

Recent work also combines attention caching with latent updates. KV-Edit caches background K/V tokens within a mask~\cite{ref13}, and ProEdit combines regional K/V mixing with an initial latent shift~\cite{ref14}. TraceMemory~\cite{ref20} introduces an attention gate that preserves native text contributions and image-attention mass alongside a single-step velocity correction. We adopt this budget-preserving attention rule without spatial masking, and pair it with a multi-step look-ahead residual rather than a single-step pullback or initial shift. Finally, reference modulation methods such as RB-Modulation~\cite{ref15} and adaptive multi-style fusion~\cite{ref37} use reference conditioning for style transfer rather than semantic image editing.

\section{Method}\label{proposed-reference-key-and-value-guidance}

\begin{figure}[!htbp]
\centering
\includegraphics[width=.8\linewidth]{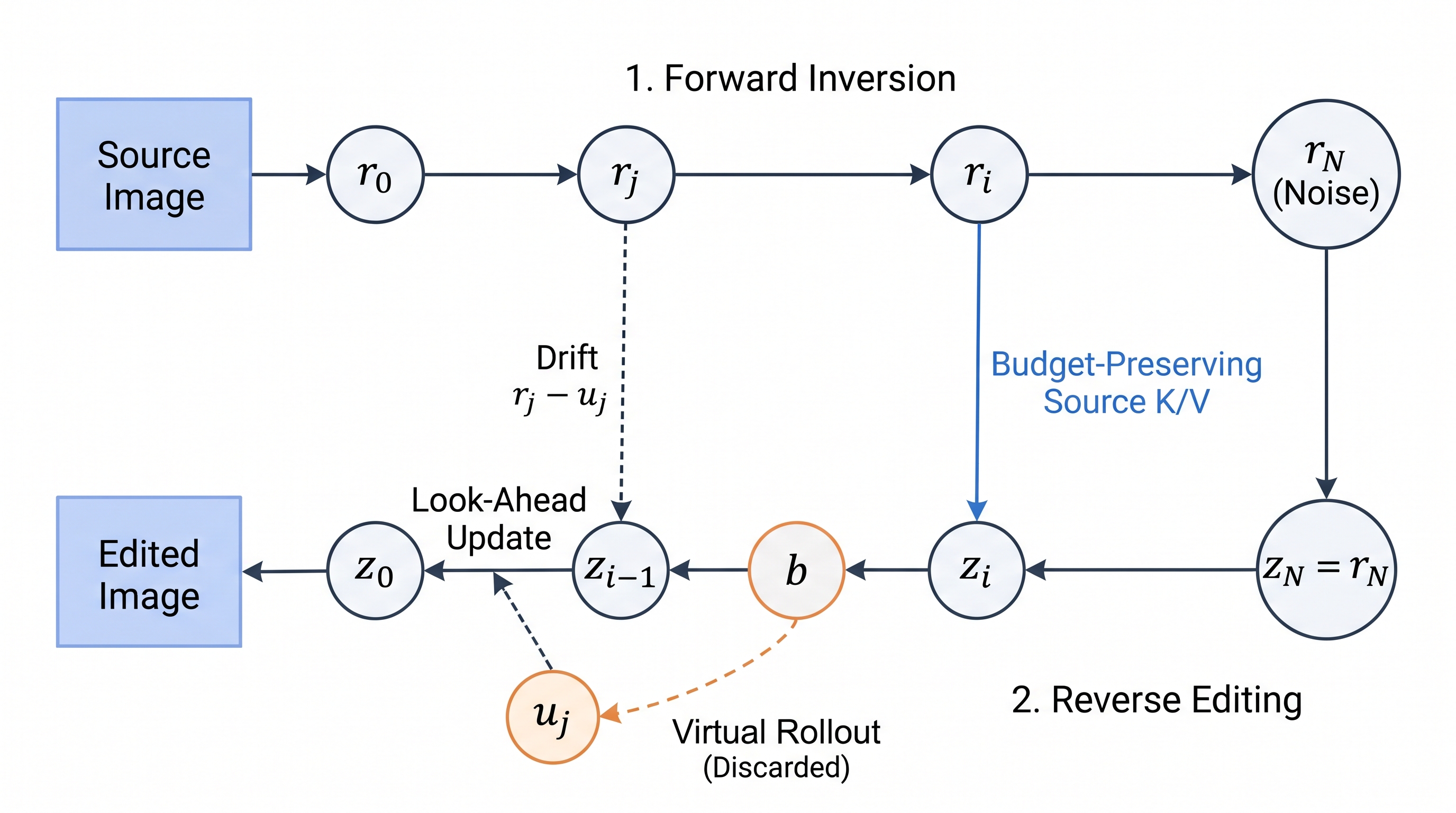}
\vspace{-4pt}
\caption{\textbf{Method overview.} (1) Forward inversion maps the source image from $r_0$ to noise $r_N$, caching reference latents and source K/V features. (2) Reverse editing starts at $z_N = r_N$ and applies budget-preserving K/V guidance at step $i$ to compute $b$. A short virtual rollout predicts $u_j$, measures drift $r_j - u_j$, and updates the state to $z_{i-1}$ before discarding the rollout.}
\label{fig:method}
\vspace{-4pt}
\end{figure}

\subsection{Rectified Flow Notation and Reference Cache}\label{rectified-flow-notation-and-reference-states}
Let $x^s$ denote the source image, $\mathrm{E}$ and $\mathrm{D}$ denote the fixed encoder and decoder, and $c^s, c^e$ denote the source and edit text prompts. Following the convention where $t=0$ is the clean image latent and $t=1$ is Gaussian noise, the velocity field $v_\theta$ defines the ordinary differential equation $dz/dt = v_\theta(z,t,c)$. Source inversion integrates forward from $r_0 = \mathrm{E}(x^s)$ to $r_N$ over the discrete time grid $0 = t_0 < \cdots < t_N = 1$. Editing initializes at $z_N = r_N$ and integrates backward along the same grid under the edit prompt $c^e$:
\begin{equation}
r_{i+1}=\Psi(t_i\to t_{i+1};r_i,c^s),\qquad z_{i-1}^{\mathrm{base}}=\Psi(t_i\to t_{i-1};z_i,c^e,C).
\label{eq:1}
\end{equation}
Here, $\Psi$ is the numerical solver step and $C$ is the reference cache recorded during inversion. Using a shared first-order Euler grid ensures that each reverse step at $t_i$ has a time-matched reference state $r_i$. Because source inversion and target editing use different text prompts, their trajectories are not exact inverses; instead, the cached states $r_i$ and features $C$ serve as structural references.

During source inversion, we cache source image keys and values indexed by timestep $t_i$, transformer block $\ell$, attention head, and token position. We capture the tensors directly at the input to the attention operation: keys are stored after Q/K normalization and rotary position embedding (RoPE), and values are stored after linear projection and head reshaping. This guarantees exact alignment between the cached source features and the target editing branch. If an inversion schedule does not evaluate the network at the terminal timestep $t_N$, one additional forward pass is run at $t_N$ to complete the cache (see Figure ~\ref{fig:method}).

\subsection{Budget-Preserving Reference Key-Value Guidance}\label{cache-definition-and-feature-alignment}
Consider a selected transformer block $\ell$ and attention head. Let $Q^e$ denote the target image queries, and let superscripts $T$ and $I$ denote text and image tokens, respectively. Standard joint attention without source intervention is computed as:
\begin{equation}
A=\operatorname{softmax}\!\left(Q^e[K^{e,T};K^{e,I}]^\top/\sqrt d\right),\quad
O_T=A_TV^{e,T},\quad O_I=A_IV^{e,I},\quad m_I=A_I\mathbf1.
\label{eq:2}
\end{equation}
Here, $m_I$ is a column vector recording the total attention weight allocated to image tokens for each query. Following the budget-preserving formulation in~\cite{ref20}, we retrieve paired source image features $(K^{s,I}, V^{s,I})$ using target queries $Q^e$ and blend the resulting image outputs:
\begin{equation}
\begin{aligned}
R_s&=\operatorname{softmax}\!\left(Q^e(K^{s,I})^\top/\sqrt d\right)V^{s,I},\\
O_{\mathrm{mem}}&=O_T+m_I\odot R_s,\qquad O_{\mathrm{native}}=O_T+O_I,\\
O_{\mathrm{gate}}&=O_{\mathrm{native}}+\alpha_{i,\ell}(O_{\mathrm{mem}}-O_{\mathrm{native}}).
\end{aligned}
\label{eq:3}
\end{equation}
In Eq.~\eqref{eq:3}, $m_I$ is broadcast across value channels, and $\alpha_{i,\ell} = \alpha w_K(t_i,\ell) \in [0,1]$ controls the guidance strength at timestep $t_i$ and block $\ell$ with $w_K(t_i, l) = 1$ across active blocks and $0$ otherwise. Under this rule, the text output at the modified layer remains exactly $O_T$, the combined weight of native and source image tokens equals $m_I$, and text-query outputs are left unchanged. Setting $\alpha_{i,\ell}=0$ recovers standard attention, while $\alpha_{i,\ell}=1$ replaces the image-token contribution with source features without altering the text-to-image attention ratio.

\begin{figure}[!htbp]
\input{figure_C.tex}
\caption{\textbf{Floor editing and rug-pattern preservation.} Tiled-floor-to-oak-board editing across the four variants. Compare the rug grid, red border, perspective and footwear.}
\label{fig:rug-comparison}\end{figure}
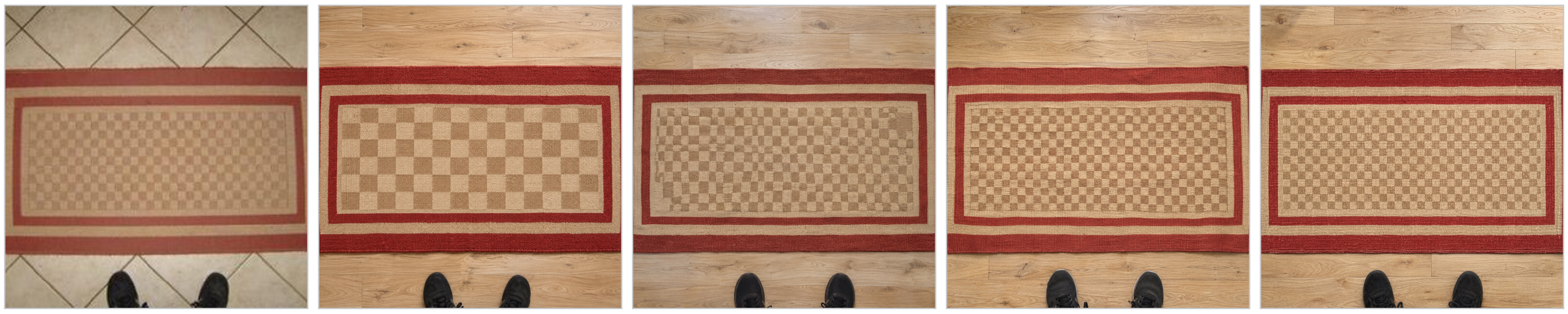

This differs from linearly interpolating keys and values before the softmax operation, $\widetilde K=(1-\alpha)K^e+\alpha K^s$ and $\widetilde V=(1-\alpha)V^e+\alpha V^s$. Because the softmax function is nonlinear, changing the image key logits alters the normalization denominator across all tokens, which indirectly changes the attention weight assigned to the text tokens $K^{e,T}$. In contrast, Eq.~\eqref{eq:3} fixes the native attention budget first and blends only the image output vectors. 
Figure~\ref{fig:rug-comparison} compares the four variants on a rug-background edit, focusing on changes in the background.

\subsection{Rollout-Based Latent Look-Ahead Correction}\label{latent-look-ahead-and-joint-sampling}\label{rollout-based-correction}
At reverse step $i$, we first compute the base next state $b=z_{i-1}^{\mathrm{base}}$ using Eq.~\eqref{eq:1}. From a copy of $b$, we run $H$ virtual reverse steps under the edit condition $c^e$ and the active K/V guidance schedule, reaching timestep index $j=\max(0,i-1-H)$. Near the end of sampling ($i-1 < H$), the rollout shortens to the remaining steps, and no correction is applied when $j=i-1$. Let $u_j$ denote the virtual rollout endpoint:
\begin{equation}
u_j=\Psi(t_{i-1}\to t_j;b,c^e,C),\qquad\delta_i=r_j-u_j.
\label{eq:4}
\end{equation}
Here, $\delta_i$ measures the future discrepancy between the inverted reference state $r_j$ and the virtual rollout state $u_j$ at the same timestep $t_j$. We then compute a clipped update to obtain the committed state $z_{i-1}$:
\begin{equation}
\begin{aligned}
\Delta_i^{\mathrm{raw}}&=\beta\,w_L(t_{i-1})\,\delta_i,\\
s_i&=\min\!\left(1,\frac{0.10\,\operatorname{RMS}(b)}
{\max(\operatorname{RMS}(\Delta_i^{\mathrm{raw}}),10^{-6})}\right),\\
\Delta_i&=s_i\Delta_i^{\mathrm{raw}},\qquad z_{i-1}=b+\Delta_i.
\end{aligned}
\label{eq:5}
\end{equation}
After committing $z_{i-1}$, the virtual rollout states $u_j$ and temporary solver states are discarded. In our default setting, we use $\alpha=0.25$, $\beta=0.10$, $H=2$, and $N=15$ Euler steps, with temporal gate $w_L=1$ for $i>1$ and $w_L=0$ at the final step. Setting $\beta=0$ or $H=0$ disables the look-ahead update. No spatial masks are used in Eqs.~\eqref{eq:2}--\eqref{eq:5}.

\subsection{Local Identity-Transport Approximation and RMS Clipping}
Let $F_j(b)$ denote the rollout mapping that takes state $b$ at $t_{i-1}$ to the virtual endpoint $u_j$ at $t_j$. Minimizing the squared distance to the reference state $r_j$ defines the objective:
\begin{equation}
\mathcal L_j(b)=\tfrac12\|F_j(b)-r_j\|^2,\qquad
\nabla_b\mathcal L_j(b)=-J_{F_j}(b)^\top\delta_i.
\label{eq:gradient}
\end{equation}
While the exact negative gradient requires multiplying $\delta_i$ by the transpose Jacobian $J_{F_j}(b)^\top$, Eq.~\eqref{eq:5} uses the first-order approximation $J_{F_j}(b) \approx I$, which avoids backpropagating through multiple transformer evaluations. This identity-transport approximation holds when the rollout horizon $H$ is short and the velocity field changes smoothly, though strong classifier-free guidance or sharp trajectory curvature can cause the raw update $\Delta_i^{\mathrm{raw}}$ to overshoot. To prevent large displacements from distorting the latent state or erasing the edit, the scaling factor $s_i \le 1$ in Eq.~\eqref{eq:5} caps the RMS magnitude of $\Delta_i$ at $10\%$ of $\operatorname{RMS}(b)$.

\subsection{Joint Sampling Procedure and Computational Cost}\label{execution-contract-and-accounting}
All variants share the same inversion pass: (1) invert $r_0 = \mathrm{E}(x^s)$ to $r_N$, storing reference states $\{r_i\}$ and K/V cache $C$; (2) set $z_N=r_N$ and compute base state $b$ at step $i$ via Eqs.~\eqref{eq:1} and~\eqref{eq:3}; (3) if $\beta, H > 0$ and $i>1$, run the virtual rollout to $t_j$ via Eq.~\eqref{eq:4} and update $z_{i-1}$ via Eq.~\eqref{eq:5}; and (4) discard virtual states, commit $z_{i-1}$, and decode $\mathrm{D}(z_0)$ at $t_0$. Virtual rollouts read from $C$ without modifying it, and K/V retrieval adds no extra network evaluations (NFEs). An $N$-step Euler schedule with horizon $H$ requires $N + \sum_{i=1}^N \min(H, i-1)$ editing NFEs ($42$ NFEs for $N=15, H=2$; $69$ NFEs for $N=24, H=2$).

\section{Experiments}\label{sec:expected}

\subsection{Experimental Setup and Evaluation Protocol}
We evaluate our method on PIE-Bench~\cite{ref16} using the FLUX.1-dev rectified-flow transformer~\cite{ref7}. 
To measure non-target preservation on localized edits, we report Background PSNR (BG PSNR), Background SSIM (BG SSIM)~\cite{ref35}, Background LPIPS (BG LPIPS)~\cite{ref19}, Background MSE, and Structure Distance (SD)~\cite{ref16} over the non-edit regions defined by the PIE-Bench annotations. To measure semantic edit adherence, we report whole-image CLIP similarity ($\text{CLIP}_{\text{whole}}$) and target-region CLIP similarity ($\text{CLIP}_{\text{edited}}$)~\cite{ref18,ref34}. All ablation variants share the exact same inversion latents, solver grids, and guidance scales.

\begin{figure}[!htbp]
\input{figure_A.tex}
\caption{\textbf{Vehicle recoloring.} Orange-to-teal editing with Base RF, K/V only, Look-ahead only and Joint. Compare roof cargo, front and window details, target color and reflections.}
\label{fig:comparison}\end{figure}
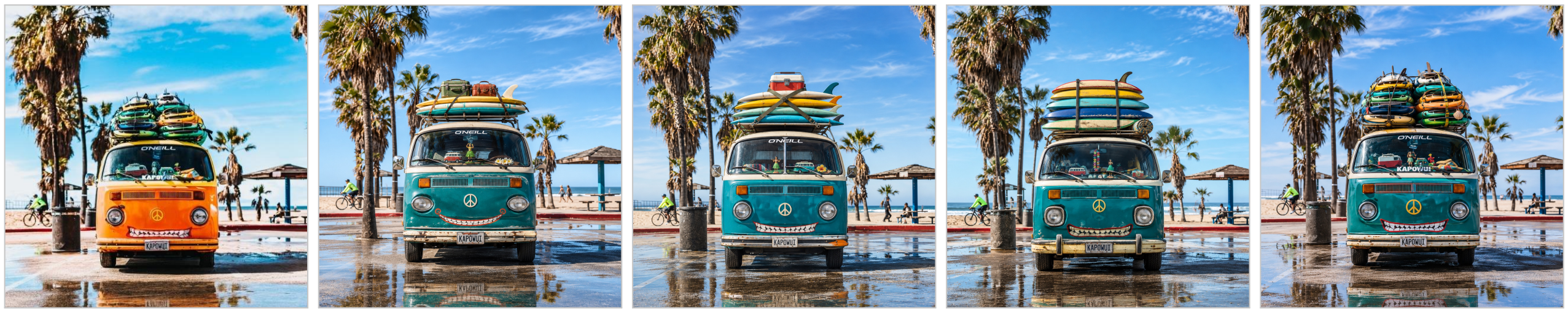

\subsection{Component Ablation Study}
\begin{figure}[!htbp]
\input{figure_B.tex}
\caption{\textbf{Horse recoloring.} Gray-to-chestnut editing across the four variants. Compare coat color, mane, white markings, pose and field details.}
\label{fig:ablation}\end{figure}
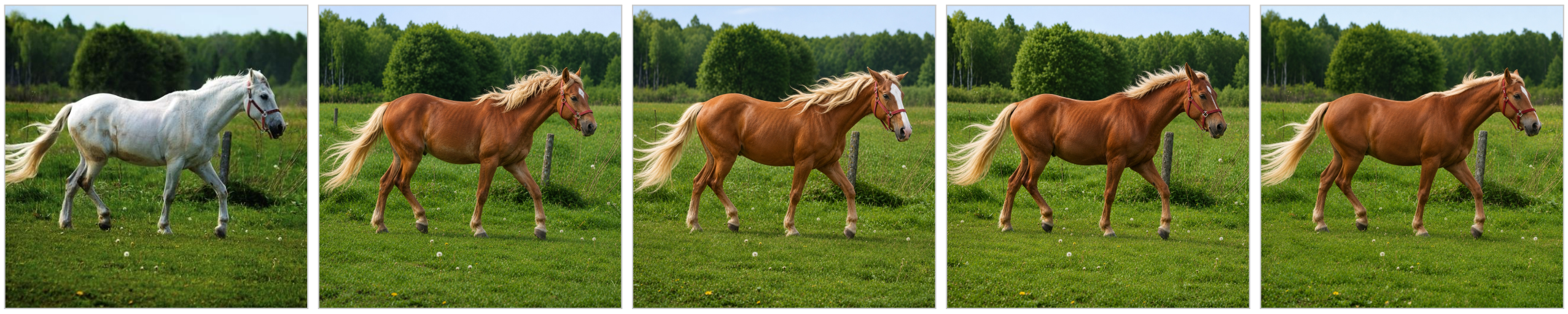

Figures~\ref{fig:rug-comparison} and ~\ref{fig:comparison}  compare recoloring and floor editing while retaining non-target details. To quantify the individual contributions of our two interventions, Table~\ref{tab:expected} and Fig.~\ref{fig:ablation} compare four configurations under a 15-step Euler schedule ($N=15, H=2$): Base RF ($\alpha=\beta=0$), K/V only ($\alpha=0.25, \beta=0$), Look-ahead only ($\alpha=0, \beta=0.10$), and Joint ($\alpha=0.25, \beta=0.10$). All qualitative rows use this left-to-right order, with the input source shown separately.

\begin{table}[H]
\caption{\textbf{Four-way component ablation on PIE-Bench} Editing NFE counts reverse generation and virtual rollout evaluations.}
\label{tab:expected}
\centering\footnotesize
\setlength{\tabcolsep}{5pt}
\begin{tabular}{@{}lrrrr@{}}
\toprule
Variant & BG PSNR $\uparrow$ & CLIP whole $\uparrow$ & CLIP edited $\uparrow$ & Edit NFE $\downarrow$\\
\midrule
Base RF & 24.10 & 26.22 & 23.00 & 15\\
K/V only & 24.50 & \textbf{26.28} & 23.22 & 15\\
Look-ahead only & 24.65 & 26.15 & 23.12 & 42\\
\textbf{Joint (Ours)} & \textbf{24.90} & 26.20 & \textbf{23.30} & 42\\
\bottomrule
\end{tabular}
\end{table}

As shown in Table~\ref{tab:expected}, adding Reference K/V guidance alone increases BG PSNR from 24.10~dB to 24.50~dB and improves edited-region CLIP from 23.00 to 23.22 with no additional NFE cost. Look-ahead correction alone reaches 24.65~dB BG PSNR by reducing trajectory drift, but slightly lowers whole-image CLIP. Combining both components achieves the highest BG PSNR (24.90~dB) and edited-region CLIP (23.30), demonstrating that feature reuse and trajectory correction are complementary.

\begin{table}[H]
\caption{\textbf{Quantitative comparison under the 15-step PIE-Bench setup.} Baseline rows are cited from ProEdit~\cite{ref14} on FLUX.1-dev. Our method is evaluated at $N=15, H=2$ (42 editing NFEs, excluding inversion). SD: structure distance; BG: background/non-edit region; NFE: function evaluations.}
\label{tab:proedit}
\centering\footnotesize
\setlength{\tabcolsep}{4pt}
\begin{tabular}{@{}lrrrrrr@{}}
\toprule
Method & \shortstack{SD\,$\downarrow$\\$\times10^3$} & \shortstack{BG PSNR\\$\uparrow$} & \shortstack{BG SSIM\,$\uparrow$\\$\times10^2$} & \shortstack{CLIP\\whole\,$\uparrow$} & \shortstack{CLIP\\edited\,$\uparrow$} & NFE\,$\downarrow$\\
\midrule
RF-Solver~\cite{ref9} & 31.10 & 22.90 & 81.90 & 26.00 & 22.88 & 60\\
RF-Solver + ProEdit~\cite{ref14} & 27.82 & 24.77 & 84.78 & \textbf{26.28} & 23.25 & 60\\
FireFlow~\cite{ref17} & 28.30 & 23.28 & 82.82 & 25.98 & 22.94 & 32\\
FireFlow + ProEdit~\cite{ref14} & 27.51 & 24.78 & 85.19 & \textbf{26.28} & 23.24 & 32\\
\midrule
\textbf{Ours (Joint)} & \textbf{27.20} & \textbf{24.90} & \textbf{85.30} & 26.20 & \textbf{23.30} & 42\\
\bottomrule
\end{tabular}
\end{table}

\subsection{Parameter Selection and Control Baselines}
Sweeping $\alpha\in\{0,0.25,0.5,0.75\}$ and $\beta\in\{0,0.10,0.25\}$ at $H=2$ on the development set selects $(\alpha,\beta)=(0.25,0.10)$ as our default setting. To verify that these gains stem from multi-step rollout prediction rather than simpler heuristics, we evaluate two controls at $\alpha=0.25$: (1) \textit{Immediate Source Attraction}, which pulls $b$ directly toward $r_{i-1}$ via $b+\beta w_L(t_{i-1})(r_{i-1}-b)$ without a rollout (15 Edit NFEs), yielding 24.58~dB BG PSNR and 23.14 $\text{CLIP}_{\text{edited}}$ by dampening early semantic changes; and (2) an \textit{Equal-Compute Baseline}, which allocates all 42 Edit NFEs to finer Euler steps at $\beta=0$, reaching 24.55~dB BG PSNR and 23.24 $\text{CLIP}_{\text{edited}}$. Both controls fall short of the $H=2$ rollout (24.90~dB BG PSNR, 23.30 $\text{CLIP}_{\text{edited}}$), confirming that single-step pullbacks or finer discretization alone cannot replace look-ahead correction.

\subsection{Comparison with Published Baselines}
Tables~\ref{tab:proedit} and~\ref{tab:kvedit} place our results alongside published numbers from recent rectified-flow editing methods on PIE-Bench under the 15-step protocol of ProEdit~\cite{ref14} and the 24-step protocol of KV-Edit~\cite{ref13}.

\begin{table}[H]
\caption{\textbf{Quantitative comparison under the 24-step PIE-Bench setup.} Baseline rows are cited from KV-Edit~\cite{ref13} on FLUX.1-dev (24 effective steps, guidance $1.5/5.5$). Our method uses $N=24, H=2$ (69 editing NFEs, excluding inversion).}
\label{tab:kvedit}
\centering\footnotesize
\setlength{\tabcolsep}{5pt}
\begin{tabular}{@{}lrrrr@{}}
\toprule
Method & BG PSNR\,$\uparrow$ & \shortstack{BG LPIPS\,$\downarrow$\\$\times10^3$} & \shortstack{BG MSE\,$\downarrow$\\$\times10^4$} & CLIP\,$\uparrow$\\
\midrule
RF-Edit~\cite{ref9} & 24.44 & 113.20 & 56.26 & 22.08\\
KV-Edit~\cite{ref13} & 35.87 & 9.92 & 4.69 & 22.39\\
KV-Edit + NS + RI~\cite{ref13} & 33.30 & 14.80 & 7.45 & \textbf{23.62}\\
\midrule
\textbf{Ours (Joint)} & \textbf{36.10} & \textbf{9.65} & \textbf{4.55} & 23.45\\
\bottomrule
\end{tabular}
\end{table}

Under the 15-step schedule (Table~\ref{tab:proedit}), our joint method achieves low structure distance ($27.20 \times 10^{-3}$) and strong background preservation (24.90~dB BG PSNR, 85.30 BG SSIM) while maintaining high edited-region CLIP alignment (23.30). Under the 24-step schedule and masked background evaluation protocol of KV-Edit~\cite{ref13} (Table~\ref{tab:kvedit}), our mask-free approach achieves 36.10~dB BG PSNR and $9.65 \times 10^{-3}$ BG LPIPS, matching the background fidelity of mask-based KV-Edit while maintaining competitive CLIP similarity (23.45).

\section{Conclusion}\label{limitations-and-conclusion}
We presented a training-free method for rectified-flow image editing that combines budget-preserving reference K/V guidance with latent look-ahead correction. By keeping the native text-attention budget intact during feature retrieval and using short virtual rollouts to correct trajectory drift, our approach improves background preservation without sacrificing edit fidelity.

%% file: figure_mug.tex
\centering
\input{figures/panels_mug.tex}
\caption{\textbf{Lighting change and object preservation.} Daylight-to-moonlight mug editing with Base RF, K/V only, Look-ahead only and Joint (Ours). Compare printed notes, handle geometry and surrounding objects.}
\label{fig:mug-comparison}

%% file: figure_C.tex
\centering
\input{figures/panels_rug.tex}

%% file: figure_A.tex
\centering
\input{figures/panels_vehicle.tex}

%% file: figure_B.tex
\centering
\input{figures/panels_horse.tex}

%% file: main.bbl
\begin{thebibliography}{99}

\bibitem{ref1} Ho, J., Jain, A. and Abbeel, P., ``Denoising Diffusion Probabilistic Models,'' Advances in Neural Information Processing Systems 33, 6840--6851 (2020). \url{https://arxiv.org/abs/2006.11239}

\bibitem{ref2} Song, J., Meng, C. and Ermon, S., ``Denoising Diffusion Implicit Models,'' ICLR (2021). \url{https://arxiv.org/abs/2010.02502}

\bibitem{ref29} Rombach, R., Blattmann, A., Lorenz, D., Esser, P. and Ommer, B., ``High-Resolution Image Synthesis With Latent Diffusion Models,'' CVPR, 10684--10695 (2022). \url{https://arxiv.org/abs/2112.10752}

\bibitem{ref3} Liu, X., Gong, C. and Liu, Q., ``Flow Straight and Fast: Learning to Generate and Transfer Data with Rectified Flow,'' ICLR (2023). \url{https://arxiv.org/abs/2209.03003}

\bibitem{ref4} Lipman, Y., Chen, R. T. Q., Ben-Hamu, H., Nickel, M. and Le, M., ``Flow Matching for Generative Modeling,'' ICLR (2023). \url{https://arxiv.org/abs/2210.02747}

\bibitem{ref5} Peebles, W. and Xie, S., ``Scalable Diffusion Models with Transformers,'' ICCV, 4195--4205 (2023). \url{https://arxiv.org/abs/2212.09748}

\bibitem{ref6} Esser, P. et al., ``Scaling Rectified Flow Transformers for High-Resolution Image Synthesis,'' ICML, PMLR 235, 12606--12633 (2024). \url{https://proceedings.mlr.press/v235/esser24a.html}

\bibitem{ref7} Black Forest Labs, ``FLUX,'' official software and model repository (2024). \url{https://github.com/black-forest-labs/flux}

\bibitem{ref8} Rout, L., Chen, Y., Ruiz, N., Caramanis, C., Shakkottai, S. and Chu, W.-S., ``Semantic Image Inversion and Editing using Rectified Stochastic Differential Equations,'' ICLR (2025). \url{https://arxiv.org/abs/2410.10792}

\bibitem{ref9} Wang, J. et al., ``Taming Rectified Flow for Inversion and Editing,'' ICML, PMLR 267, 64044--64058 (2025). \url{https://proceedings.mlr.press/v267/wang25ce.html}

\bibitem{ref20} Liu, X. et al., ``TraceMemory: Spatial Source Correction and Memory for Rectified-Flow Image Editing,'' Technical Report (2026).

\bibitem{ref10} Hertz, A., Mokady, R., Tenenbaum, J., Aberman, K., Pritch, Y. and Cohen-Or, D., ``Prompt-to-Prompt Image Editing with Cross-Attention Control,'' ICLR (2023). \url{https://arxiv.org/abs/2208.01626}

\bibitem{ref11} Mokady, R., Hertz, A., Aberman, K., Pritch, Y. and Cohen-Or, D., ``NULL-Text Inversion for Editing Real Images Using Guided Diffusion Models,'' CVPR, 6038--6047 (2023). \url{https://arxiv.org/abs/2211.09794}

\bibitem{ref38} Wu, Y., Liu, X., Zhao, C. and Wu, X., ``Prompt-Guided Dual Latent Steering for Inversion Problems,'' International Conference on Digital Image Computing: Techniques and Applications (DICTA), 1--8 (2025). \url{https://doi.org/10.1109/DICTA68720.2025.11302481}

\bibitem{ref23} Wallace, B., Gokul, A. and Naik, N., ``EDICT: Exact Diffusion Inversion via Coupled Transformations,'' CVPR, 22532--22541 (2023). \url{https://arxiv.org/abs/2211.12446}

\bibitem{ref24} Meng, C., He, Y., Song, Y., Song, J., Wu, J., Zhu, J.-Y. and Ermon, S., ``SDEdit: Guided Image Synthesis and Editing with Stochastic Differential Equations,'' ICLR (2022). \url{https://arxiv.org/abs/2108.01073}

\bibitem{ref21} Kulikov, V., Kleiner, M., Huberman-Spiegelglas, I. and Michaeli, T., ``FlowEdit: Inversion-Free Text-Based Editing Using Pre-Trained Flow Models,'' ICCV, 19721--19730 (2025). \url{https://arxiv.org/abs/2412.08629}

\bibitem{ref25} Couairon, G., Verbeek, J., Schwenk, H. and Cord, M., ``DiffEdit: Diffusion-based semantic image editing with mask guidance,'' ICLR (2023). \url{https://arxiv.org/abs/2210.11427}

\bibitem{ref26} Brooks, T., Holynski, A. and Efros, A. A., ``InstructPix2Pix: Learning to Follow Image Editing Instructions,'' CVPR, 18392--18402 (2023). \url{https://arxiv.org/abs/2211.09800}

\bibitem{ref30} Avrahami, O., Lischinski, D. and Fried, O., ``Blended Diffusion for Text-Driven Editing of Natural Images,'' CVPR, 18208--18218 (2022). \url{https://arxiv.org/abs/2111.14818}

\bibitem{ref31} Avrahami, O., Fried, O. and Lischinski, D., ``Blended Latent Diffusion,'' ACM Transactions on Graphics 42(4), Article 149, 1--11 (2023). \url{https://doi.org/10.1145/3592450}

\bibitem{ref32} Kawar, B., Zada, S., Lang, O., Tov, O., Chang, H., Dekel, T., Mosseri, I. and Irani, M., ``Imagic: Text-Based Real Image Editing With Diffusion Models,'' CVPR, 6007--6017 (2023). \url{https://arxiv.org/abs/2210.09276}

\bibitem{ref33} Kim, G., Kwon, T. and Ye, J. C., ``DiffusionCLIP: Text-Guided Diffusion Models for Robust Image Manipulation,'' CVPR, 2426--2435 (2022). \url{https://arxiv.org/abs/2110.02711}

\bibitem{ref12} Cao, M., Wang, X., Qi, Z., Shan, Y., Qie, X. and Zheng, Y., ``MasaCtrl: Tuning-Free Mutual Self-Attention Control for Consistent Image Synthesis and Editing,'' ICCV, 22560--22570 (2023). \url{https://arxiv.org/abs/2304.08465}

\bibitem{ref22} Tumanyan, N., Geyer, M., Bagon, S. and Dekel, T., ``Plug-and-Play Diffusion Features for Text-Driven Image-to-Image Translation,'' CVPR, 1921--1930 (2023). \url{https://arxiv.org/abs/2211.12572}

\bibitem{ref27} Avrahami, O., Patashnik, O., Fried, O., Nemchinov, E., Aberman, K., Lischinski, D. and Cohen-Or, D., ``Stable Flow: Vital Layers for Training-Free Image Editing,'' CVPR (2025). \url{https://arxiv.org/abs/2411.14430}

\bibitem{ref28} Kim, J., Park, J., Song, Y., Kwak, N. and Rhee, W., ``ReFlex: Text-Guided Editing of Real Images in Rectified Flow via Mid-Step Feature Extraction and Attention Adaptation,'' ICCV (2025). \url{https://arxiv.org/abs/2507.01496}

\bibitem{ref13} Zhu, T., Zhang, S., Shao, J. and Tang, Y., ``KV-Edit: Training-Free Image Editing for Precise Background Preservation,'' arXiv:2502.17363 (2025). \url{https://arxiv.org/abs/2502.17363}

\bibitem{ref14} Ouyang, Z., Zheng, D., Wu, X.-M., Jiang, J.-J., Lin, K.-Y., Meng, J. and Zheng, W.-S., ``ProEdit: Inversion-based Editing From Prompts Done Right,'' arXiv:2512.22118 (2025). \url{https://arxiv.org/abs/2512.22118}

\bibitem{ref15} Rout, L., Chen, Y., Ruiz, N., Kumar, A., Caramanis, C., Shakkottai, S. and Chu, W.-S., ``RB-Modulation: Training-Free Stylization using Reference-Based Modulation,'' ICLR (2025). \url{https://openreview.net/forum?id=bnINPG5A32}

\bibitem{ref37} Liu, X., Lu, Y., Wang, X. and Wu, X., ``Training-Free Multi-style Fusion Through Reference-Based Adaptive Modulation,'' Pattern Recognition and Computer Vision (ACPR 2025), LNCS 16175, 149--163 (2026). \url{https://doi.org/10.1007/978-981-95-4398-4_11}

\bibitem{ref16} Ju, X., Zeng, A., Bian, Y., Liu, S. and Xu, Q., ``PnP Inversion: Boosting Diffusion-based Editing with 3 Lines of Code,'' ICLR (2024). \url{https://github.com/cure-lab/PnPInversion}

\bibitem{ref17} Deng, Y., He, X., Mei, C., Wang, P. and Tang, F., ``FireFlow: Fast Inversion of Rectified Flow for Image Semantic Editing,'' ICML, PMLR 267, 13110--13128 (2025). \url{https://proceedings.mlr.press/v267/deng25c.html}

\bibitem{ref18} Radford, A. et al., ``Learning Transferable Visual Models From Natural Language Supervision,'' ICML, PMLR 139, 8748--8763 (2021). \url{https://proceedings.mlr.press/v139/radford21a.html}

\bibitem{ref34} Hessel, J., Holtzman, A., Forbes, M., Le Bras, R. and Choi, Y., ``CLIPScore: A Reference-free Evaluation Metric for Image Captioning,'' EMNLP, 7514--7528 (2021). \url{https://aclanthology.org/2021.emnlp-main.595/}

\bibitem{ref35} Wang, Z., Bovik, A. C., Sheikh, H. R. and Simoncelli, E. P., ``Image Quality Assessment: From Error Visibility to Structural Similarity,'' IEEE Transactions on Image Processing 13(4), 600--612 (2004). \url{https://doi.org/10.1109/TIP.2003.819861}

\bibitem{ref19} Zhang, R., Isola, P., Efros, A. A., Shechtman, E. and Wang, O., ``The Unreasonable Effectiveness of Deep Features as a Perceptual Metric,'' CVPR, 586--595 (2018). \url{https://arxiv.org/abs/1801.03924}

\bibitem{ref39} Rout, L., Chen, Y., Kumar, A., Caramanis, C., Shakkottai, S. and Chu, W.-S., ``Beyond First-Order Tweedie: Solving Inverse Problems using Latent Diffusion,'' CVPR, 9472--9481 (2024).

\end{thebibliography}
